%% file: CameraReady2027.tex
\documentclass[letterpaper]{article}
\usepackage{aaai2027}
\usepackage[hyphens]{url}
\usepackage{graphicx}
\usepackage{natbib}
\usepackage{caption}
\usepackage{amsmath}
\usepackage{bm}
\usepackage{amssymb}
\usepackage{algorithm}
\usepackage{algpseudocode}
\DeclareCaptionStyle{ruled}{labelfont=normalfont,labelsep=colon,strut=off}

\usepackage{booktabs}
\usepackage{multirow}
\usepackage{array}
\usepackage{tabularx}

\title{ReFT: Recursive Reconstruction of Parametric Feature Trees from B-Rep Models}
\author{
    Jiahao Li\textsuperscript{\rm 1}\equalcontrib, Qingwang Zhang\textsuperscript{\rm 1}\equalcontrib, Yusheng Luo\textsuperscript{\rm 1}, Haoyu Li\textsuperscript{\rm 1}, Keyan Zeng\textsuperscript{\rm 1}\\ Ding Wang\textsuperscript{\rm 2}\corresponding, Zhang Xiayang\textsuperscript{\rm 2}, Kun Zhao\textsuperscript{\rm 2}, Xiangdong Zhou\textsuperscript{\rm 1}\corresponding
}
\affiliations{
    \textsuperscript{\rm 1}College of Computer Science and Artificial Intelligence, Fudan University\\
    \textsuperscript{\rm 2}Midea Group
    \\
    \{lijiahao25, zhangqw25, ycluo26, lihaoyu25, kyceng25\}@m.fudan.edu.cn\\
    \{ding2.wang, xiayang.zhang, zhaokun32\}@midea.com, xdzhou@fudan.edu.cn

}

\begin{document}

\maketitle

\input{Sections/Abstract}
\input{Sections/Introduction}
\input{Sections/RelatedWork}
\input{Sections/Overview}

\input{Sections/ProposalNet}
\input{Sections/Recovery}
\input{Sections/Experiment}
\input{Sections/Conclusion}

\appendix

\begin{figure*}[t]
\centering
{\huge\textbf{Appendix}}
\end{figure*}

\renewcommand{\thefigure}{A\arabic{figure}}
\renewcommand{\thetable}{A\arabic{table}}
\setcounter{figure}{0}
\setcounter{table}{0}

\input{Appendix/Overview}
\input{Appendix/Recovery}
\input{Appendix/EvaluationDetails}
\input{Appendix/AdditionalQualitativeResults}

\bibliography{aaai2027}

\end{document}

%% file: Sections/Abstract.tex
\begin{abstract}
Recovering construction history from Boundary Representation (B-Rep) models is essential for downstream tasks such as parametric editing and simulation.
Existing approaches typically recover either Constructive Solid Geometry (CSG) decompositions over simple primitives, which provide Boolean structure but are not readily editable as parametric features, or sequence representations, which often require extensive supervision, lack interpretability, and express feature relations only in a linear form.
We propose ReFT, a recursive framework that reconstructs executable parametric feature trees from B-Rep models.
ReFT represents construction history as a recursively defined feature tree, where each node explains the current portion of the shape and propagates the remaining residual geometry to child subproblems whose additive or subtractive roles are determined by the tree topology.
At each node, a B-Rep feature proposal network first groups boundary faces into candidate operations.
For each proposed group, ReFT recovers an executable sketch-based operation by treating extrusion and revolution uniformly as planar profiles swept over a motion family; the
sweep frame is inferred from analytic surface types in the face group, and the profile is reconstructed from trimmed boundary evidence by projecting out the sweep direction.
Experiments show that ReFT achieves an IoU of 99.44\% on a challenging benchmark and generalizes well across multiple additional datasets, significantly surpassing existing state-of-the-art learning-based and geometry-based methods.
Beyond geometric fidelity, ReFT recovers plausible feature decompositions with explicit Boolean relationships, producing interpretable and executable CAD programs that support feature-level editing.
\end{abstract}

%% file: Sections/Introduction.tex
\section{Introduction}
Boundary Representation (B-Rep) is a fundamental representation scheme in industrial Computer-aided Design (CAD) systems, defining solids precisely through their boundary surfaces and associated topological structure~\cite{cad-literature1}. While precisely capturing the final geometry of a solid, it does not explicitly encode its construction history, i.e., the sequence and dependency of modeling operations, commonly referred to as the feature tree~\cite{camba2015improved}. Feature-tree reconstruction from a B-Rep model provides an operation-level parametric representation of the final geometry, which is the form needed for structured editing, design reuse, and downstream analysis. In this context, editability is not limited to adjusting isolated parameters; it requires the ability to modify, remove, or replace features while consistently updating the Boolean relationships that connect them. This makes feature-tree recovery a problem of recovering not only the final shape, but also the feature-level structure through which the shape can be edited and reused.

Despite recent advances in CAD reconstruction, existing approaches remain limited in their ability to capture the full feature-level structure. Boolean reconstruction methods represent a solid as set-theoretic compositions of primitives such as halfspaces or implicit functions~\cite{D2CSG}. While they capture Boolean structure, they do not recover the parametric feature operations used for editing in modern CAD systems. Conversely, sequence-based reconstruction methods~\cite{CADParser, Xu2021ZoneGraphs} predict ordered programs of sketch-based or feature operations, providing a more editable procedural representation. However, their linear structure encodes feature dependencies implicitly through execution order rather than an explicit hierarchy, and often leads to imprecise reconstruction of geometric details.

The difficulty of feature recovery lies in the interweaving of operations in the final boundary.
The boundary faces that survive in the final model may be fragments of features that were later trimmed, intersected, or cut away.
This complicates feature recovery; however, these fragments are not arbitrary, but are constrained by the analytic surfaces of the operations that generated them.

This motivates an operation-driven perspective of boundary evidence, where face groups serve as hypotheses for recovering executable operations under the current geometric context.
Once these hypotheses are instantiated, their residual geometry provides a new geometric context in which previously hidden or ambiguous operations may become recoverable.
The recursive structure is therefore induced by the progressive exposure of geometric evidence: each level is shaped by what the current boundary makes recoverable.
This hierarchy naturally forms a feature tree that provides a plausible explanation of the observed geometry through executable feature operations and Boolean composition.

To this end, we propose ReFT, a recursive framework for reconstructing executable parametric feature trees directly from B-Rep models. ReFT assigns each node a current shape portion to explain, attaches recovered operations to that node, and propagates the remaining residual geometry to child subproblems whose additive or subtractive roles are determined by the tree topology. At each node, a B-Rep Feature Proposal Network groups boundary faces into candidate operation hypotheses;
for each proposed group, ReFT recovers an executable sketch-based operation by treating extrusion and revolution as instances of the same sweep model: a planar profile propagated over a motion family.
The sweep frame is inferred from analytic surface types in the face group, and the profile is reconstructed by projecting the trimmed boundary evidence to factor out the sweep direction~\cite{requicha1980representations}.
The recovered operations are recursively composed into a compact feature tree whose leaves are executable CAD operations and whose internal structure explicitly represents additive and subtractive feature composition.

We show that, even without direct supervision from feature trees, since existing CAD datasets provide only sequence-level construction histories, ReFT can recover feature trees that reflect the underlying modeling intent. The recovered trees expose executable feature operations together with their additive and subtractive dependencies, enabling users to modify, remove, or replace features while preserving the structural relationships that define the model. We further demonstrate that our method generalizes well to more complex B-Rep models, leading to improved reconstruction fidelity and editability over strong baselines.

Our contributions are summarized as follows: (1) We formulate B-Rep construction-history recovery as recursive feature-tree reconstruction, recovering an executable hierarchy of feature operations by repeatedly explaining residual geometry in a tree-structured manner.
(2) We propose ReFT, a recursive framework that reconstructs
feature trees by explaining residual shapes with executable
extrude and revolve operations recovered from B-Rep feature
proposals via sweep-based operation recovery.
(3) Experiments show that ReFT substantially improves reconstruction fidelity, produces plausible feature decompositions with explicit Boolean structure, and generalizes well to complex B-Rep models.

%% file: Sections/RelatedWork.tex
\section{Related Work}

\paragraph{Neural CAD Generation and Shape Parsing.}
Neural approaches have explored editable CAD reconstruction through learned programs. DeepCAD models CAD designs as sketch-and-extrude sequences~\cite{Wu2021DeepCADAD}, while ExtrudeNet and SfmCAD extend this idea to unsupervised reconstruction of editable CAD operations from geometric inputs~\cite{Ren2022ExtrudeNetUI,Li2024SfmCADUC}. Recent language-model-based systems, such as CAD-Llama and Cadrille, further generate executable CAD programs from textual or multimodal inputs~\cite{Li2025CADLlamaLL,cadrille}. However, these methods mainly focus on forward generation or raw geometric parsing, rather than recovering feature-aligned construction trees from existing B-Rep models.

\noindent\textbf{From B-Rep Geometry to Modeling Features.}
Classical boundary-to-CSG methods convert B-Rep solids into Boolean expressions over halfspaces or primitives by analyzing separating surfaces and implicit boundary constraints~\cite{Shapiro1991ConstructionAO,Buchele2003ThreedimensionalHC}. NH-Rep further converts manifold B-Reps into Boolean trees with neural implicit halfspace leaves~\cite{Guo2022ImplicitCO}.
These methods provide strong geometric foundations, but their outputs remain low-level geometric expressions rather than human-aligned CAD features. Feature recognition offers another perspective by identifying form and machining features from B-Rep topology and geometry cues~\cite{Joshi1988GraphbasedHF,Kim1992RecognitionOF}. Recent B-Rep learning methods extend this direction with neural feature labeling and instance segmentation~\cite{brepnet,Jayaraman2021UVNetLF}, while CADOps-Net further predicts operation types and construction steps from B-Reps~\cite{Dupont2022CADOpsNetJL}.
In contrast, our proposals are not final labels: each is instantiated as an executable CAD feature, evaluated by kernel execution, and recursively converted into signed residual subproblems for feature-tree reconstruction.

\noindent\textbf{Inverse Procedural CAD Reconstruction.}
Inverse procedural reconstruction aims to recover executable CAD programs from final geometry. InverseCSG synthesizes Boolean programs over geometric primitives~\cite{Du2018InverseCSG}, while Zone Graphs partitions a B-Rep by extended surfaces and searches for sketch-extrude-Boolean sequences~\cite{Xu2021ZoneGraphs}. Their recovery capacity is constrained by primitive-level operation vocabularies or rapidly growing global search spaces, making complex feature interactions and detailed geometry difficult to reconstruct faithfully.
Recent methods recover editable construction histories from B-Reps through neural parsing, sequence decoding, or reinforcement learning~\cite{Brep2Seq,Yin2025RLCADRL,CADParser}. Although they support richer CAD operations, predicting the entire construction as a flat sequence remains challenging for models with intertwined or deeply nested features, where local errors can propagate through subsequent operations. ReFT addresses this limitation by recursively recovering executable features from progressively exposed boundary evidence and organizing them into additive and subtractive branches.

%% file: Sections/Overview.tex
\section{Problem Formulation and Overview}
\label{sec:problem_overview}

Given a target solid \(S\) represented as a B-Rep model, our goal is to recover an executable parametric feature tree that reconstructs \(S\). Unlike sequence-based CAD reconstruction, which represents construction history as a linear list of operations, we seek a Boolean feature tree \(T\): its leaf nodes are parametric feature operations, its internal nodes represent Boolean composition between feature subtrees, and its root node represents the reconstructed solid \(S\).

\subsection{Feature Tree Representation}

A feature tree represents a solid by recursively composing parametric feature operations through additive and subtractive branches. Each leaf node in $T$ stores a feature instance $o_i=(t_i,\theta_i)$, where $t_i\in\Omega$ denotes the operation type and $\theta_i$ denotes its geometric parameters. In this work, the supported operation vocabulary is $\Omega=\{\texttt{extrude},\texttt{revolve}\}$. For each operation $o_i$, we denote its solid as $G(o_i)=\mathrm{exec}(o_i)$.

For an internal node \(v\), its children are divided into additive and subtractive branches, denoted by \(C_+(v)\) and \(C_-(v)\), respectively. The geometry represented by \(v\) is recursively defined as
\begin{equation}
G(v) =
\left(
\mathop{\cup}_{u\in C_+(v)} G(u)
\right)
\setminus
\left(
\mathop{\cup}_{u\in C_-(v)} G(u)
\right).
\label{eq:tree_eval}
\end{equation}
The root node \(r\) represents the recovered solid, and feature-tree reconstruction aims to recover a tree \(T\) such that
\begin{equation}
G(r) = S.
\end{equation}
This formulation separates operation recovery from Boolean role assignment. Each leaf is recovered as a parametric feature instance, while whether it contributes additively or subtractively is determined by its position in the tree. This allows ReFT to recover feature operations locally while inducing nested Boolean structure through recursive decomposition.

\input{Figures/FigFramework}

\subsection{Overview of ReFT}

The overall framework of ReFT is illustrated in Figure~\ref{fig:main}.
ReFT reconstructs the feature tree by recursively explaining residual geometry.
Starting from the target solid \(S\), each recursion step considers a residual solid \(R\) together with a branch sign \(\sigma\in\{+,-\}\).
Here, \(R\) denotes the geometry to be explained at the current node, while \(\sigma\) specifies whether the recovered subtree is attached to its parent through an additive or subtractive branch.

\textbf{Feature proposals.}
For residual \(R\), ReFT applies a Feature Proposal Network
(\textit{ProposalNet}) to group the B-Rep faces of $R$ into candidate
feature proposals:
\begin{equation}
    \{F_i\}_{i=1}^{m} = \mathrm{ProposalNet}(R).
\end{equation}
Each proposal $F_i$ is a face group hypothesized to carry the visible
boundary evidence of a single additive feature instance.
ProposalNet predicts only additive feature proposals; subtractive
features are induced implicitly through recursion.

\textbf{Sweep-based operation recovery.}
For each proposal $F_i$, SweepFit instantiates it as a
parametric feature operation: $o_i = \text{SweepFit}(F_i)$.
SweepFit treats extrusion and revolution as instances of the
same sweep model: a planar profile swept over a one-parameter
motion family, with the motion being either translational or
rotational.
Candidate frames are inferred from analytic surface types
in $F_i$, and the profile is reconstructed by projecting
the trimmed boundary evidence to factor out the sweep
direction.
A candidate is accepted only if the generated solid correctly explains all faces in $F_i$.

\textbf{Recursive tree assembly.}
The valid operations $\{o_i\}$ recovered from all proposals are
executed and unified into a single solid $U \;=\; \mathop{\cup}\nolimits_i\, G(o_i)$.
Comparing $U$ with the current residual $R$ induces two child
residuals:
\begin{equation}
    R_+ \;=\; R \setminus U,
    \qquad
    R_- \;=\; U \setminus R,
    \label{eq:child-residuals}
\end{equation}
where $R_+$ is the geometry in $R$ not yet covered by $U$, delegated
to an additive subtree, and $R_-$ is the overshoot of $U$ beyond $R$,
delegated to a subtractive subtree.
Each subtree is processed by the same procedure, and the
Boolean role of each subtree relative to its parent is determined by
which branch it occupies.
Recursion terminates when the residual is exhausted or no proposal
yields a valid operation.

%% file: Figures/FigFramework.tex
\begin{figure*}
\centering
\includegraphics[width=.98\textwidth]{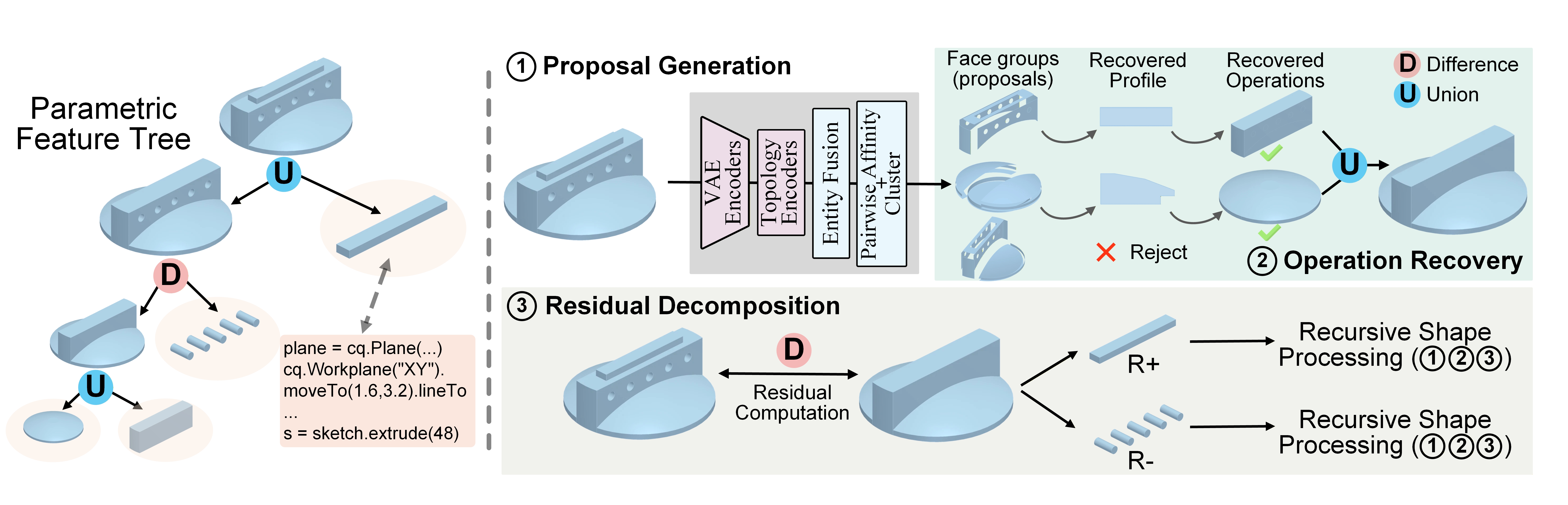}
\vspace{-5mm}
\caption{
Overview of ReFT. ProposalNet groups B-Rep faces into feature proposals, from which valid extrude or revolve operations are recovered. Residual decomposition produces additive ($R_{+}$) and subtractive ($R_{-}$) subproblems that are processed recursively to construct an executable parametric feature tree.
}
\vspace{-4mm}
 \label{fig:main}
\end{figure*}

%% file: Sections/ProposalNet.tex
\section{Feature Proposal Network}\label{sec:proposalnet}

ProposalNet turns a residual solid $R$ into a set of candidate
additive feature proposals $\{F_i\}_{i=1}^{m} = \mathrm{ProposalNet}(R)$
by grouping $R$'s faces according to additive operation membership.
The faces and edges are
encoded from geometry and topology, a learned pairwise affinity function estimates whether two foreground faces belong to the same additive operation,
and a clustering step converts these affinities into disjoint proposals.
Faces associated with subtractive cuts or other
non-additive evidence are treated as background by a foreground gate
and filtered before proposal decoding.

\textbf{Geometry Encoding.}
Each face and edge is embedded from two complementary views: a latent
code from pretrained Variational Autoencoders (VAEs)~\cite{brepgen}
capturing fine local shape, and an explicit attribute vector capturing
coarse geometric statistics,
\begin{align}
    h_i^{\text{vae}} = W_v\,\mathrm{VAE}(x_i), \quad
    h_i^{\text{attr}} = \mathrm{MLP}(a_i), \label{eq:geo_attr}
\end{align}
where $x_i$ is the entity's parametric UV grid and $a_i$ its explicit
attribute vector. The two views are combined per entity through a
learned, per-channel gate that favors the more informative view,
\begin{align}
    \alpha_i &= \sigma\bigl(\mathrm{Linear}([h_i^{\text{vae}}; h_i^{\text{attr}}])\bigr),
    \label{eq:geo_gate}\\
    h_i &= \alpha_i \odot h_i^{\text{vae}} + (1-\alpha_i)\odot h_i^{\text{attr}}.
    \label{eq:geo_fusion}
\end{align}
This yields initial face and edge embeddings $H_0^f$ and $H_0^e$.

\textbf{Topology Encoding.}
Local geometric cues alone are often ambiguous for grouping faces into CAD operations, whereas B-Rep topology explicitly captures their modeling connectivity.
We therefore propagate entity
embeddings over the B-Rep's coedge adjacency graph
$\mathcal{G}_R$ using coedge-centric message passing, following
BRepNet~\cite{brepnet}:
\begin{equation}
    (H^f, H^e) =
    \mathrm{CoedgeConv}^{(L)}(H_0^f, H_0^e;\ \mathcal{G}_R),
    \label{eq:topology_encode}
\end{equation}
grounding every entity's representation in both its own geometry and
its local topological context within $R$.

\textbf{Entity Fusion.}
Face and edge tokens are concatenated, tagged with a learned type
embedding $E^{\text{type}}$, and augmented with a spatial encoding
$P^{\text{spatial}}$ of each entity's position and orientation.
For entity $i$, let $p_i\in\mathbb{R}^3$ denote its position
(face centroid or edge midpoint), and let $q_i\in\mathbb{R}^3$ denote
its orientation (face normal or edge tangent). Using a sinusoidal
encoding $\gamma(\cdot)$~\cite{nerf}, the spatial term is
\begin{equation}
    P_i^{\text{spatial}}
    =
    \tanh(\eta)\,
    W_s\,[\gamma(p_i);\gamma(q_i)],
    \label{eq:spatial_encoding}
\end{equation}
where $\eta$ is a learned scalar gate. The fused entity sequence is
\begin{equation}
    T = [H^f; H^e] + E^{\text{type}} + P^{\text{spatial}}.
    \label{eq:entity_tokens}
\end{equation}
The sequence $T$ is refined by pre-normalization Transformer layers~\cite{transformer}. Starting from $H=T$, each of the $N$ layers updates $H$ with
$H \leftarrow H+\mathrm{Attn}(\mathrm{Norm}(H))$ followed by
$H \leftarrow H+\mathrm{FFN}(\mathrm{Norm}(H))$.
The refined face tokens $\{h_i\}_{i=1}^{n_f}$ are then used for proposal prediction.

\textbf{Prediction Heads.}
ProposalNet parameterizes two prediction functions over the refined
face tokens: a pairwise affinity function estimating whether two faces
belong to the same additive operation instance, and a foreground
function estimating whether a face is additive evidence rather than
subtractive-cut or background geometry:
\begin{equation}
    A_{ij} = \sigma\bigl(\mathrm{MLP}(\mathrm{sym}(h_i, h_j))\bigr),
    \quad
    g_i = \sigma\bigl(\mathrm{Linear}(h_i)\bigr).
    \label{eq:prediction_heads}
\end{equation}
Here $\mathrm{sym}(h_i,h_j)$ combines the sum,
absolute difference, and element-wise product of the two tokens so
that $A_{ij}=A_{ji}$ by construction. Because subtractive features are
recovered implicitly through residual decomposition rather than
predicted directly, $g_i$ only needs to separate additive evidence
from everything else.

\textbf{Proposal Decoding.}
Faces with $g_i$ above a threshold form the candidate set
$\mathcal{C}_R$, excluding faces predicted to belong to subtractive
cuts or background geometry; these are greedily merged into groups
such that every merge strictly increases the average intra-group
affinity, a variant of correlation clustering~\cite{correlation-clustering}
that does not require the number of groups in advance:
\begin{equation}
    \{F_i\}_{i=1}^{m} = \mathrm{Cluster}(\mathcal{C}_R,\ A).
    \label{eq:proposal_decode}
\end{equation}
Each group is passed to SweepFit as a feature proposal.

\textbf{Training.}
ProposalNet is supervised with per-face operation-instance labels
derived from ground-truth construction sequences, with faces from
subtractive or otherwise non-additive operations marked as background.
Writing $\mathrm{bce}(p,y) = -[y\log p + (1-y)\log(1-p)]$ for the
binary cross-entropy, the affinity head is trained over a sampled set
of face pairs $P$ restricted to non-background faces, and the
foreground head over all faces:
\begin{align}
    \mathcal{L}_{\text{pair}} &=
    \frac{1}{|P|}\sum_{(i,j)\in P} \mathrm{bce}(A_{ij}, y_{ij}),
    \label{eq:pair_loss}\\
    \mathcal{L}_{\text{fg}} &=
    \frac{1}{n_f}\sum_{i=1}^{n_f} \mathrm{bce}(g_i, y_i),
    \label{eq:fg_loss}
\end{align}
where $y_{ij}$ indicates whether faces $i,j$ share the same
ground-truth operation instance and $y_i$ indicates whether face $i$
is additive foreground. The total loss is $\mathcal{L}_{\text{prop}}
=
\mathcal{L}_{\text{pair}}
+
\lambda_{\text{fg}}
\mathcal{L}_{\text{fg}}$.

%% file: Sections/Recovery.tex
\section{Sweep-Based Operation Recovery}

Given a face proposal $F_i$, we seek to instantiate it as a parametric feature
operation $o_i$ whose generated solid $G(o_i)$ accounts for every face in the
proposal.
We approach sketch-based CAD operations from a sweep
perspective~\cite{requicha1980representations}, treating extrusion and revolution
as instances of the same underlying model: a planar profile swept along a motion
family.
Operation recovery reduces to three coordinated subproblems: inferring a
consistent sweep frame from boundary evidence, factoring out the sweep direction
to reconstruct a closed profile, and certifying that the resulting solid covers
the observed face group.

\textbf{Sweep model.}
A sketch-based feature generates a solid by sweeping a planar profile $P$
along a motion family $\{\Phi_t\}$,
\begin{equation}
    G(o) = \bigcup_{t \in I} \Phi_t(P),
    \label{eq:sweep-solid}
\end{equation}
where $I$ is the motion interval.
This work supports two instantiations.
An \emph{extrusion} translates $P$ via $\Phi_t^{\mathrm{ext}}(x) = x + t\,\mathbf{d}$
along unit direction $\mathbf{d}$, with $P$ in a plane orthogonal to $\mathbf{d}$
and $I = [t_{\min}, t_{\max}]$.
A \emph{revolution} rotates $P$ via
$\Phi_\theta^{\mathrm{rev}}(x) = c + R_{\mathbf{a}}(\theta)(x - c)$
about axis $(c, \mathbf{a})$, where $R_{\mathbf{a}}(\theta)$ is the rotation
matrix about $\mathbf{a}$ by angle $\theta$, with $P$ a meridian profile in
the $(r, z)$ half-plane and $I = [\theta_0, \theta_0 + \Delta\theta]$.
Recovering $o_i$ from $F_i$ thus reduces to finding a frame $A$, a closed
profile $P$, and an interval $I$ such that $G(o_i)$ covers every face in $F_i$.

\textbf{Frame inference.}
Candidate sweep frames are inferred from the analytic surface types in $F_i$:
translation frame candidates from face normals and surface axes, and rotation
frame candidates from axes of surfaces of revolution and compatible plane-axis
relations.
For each candidate frame $A$, a consistency check $\mathrm{FrameValid}(F_i, A)$
verifies that every face in $F_i$ can be assigned a geometrically coherent role:
under a translation frame $(\mathbf{d})$, each face is either a \emph{cap} with
normal parallel to $\mathbf{d}$, or a \emph{side} whose geometry is invariant
along $\mathbf{d}$; under a rotation frame $(c, \mathbf{a})$,
each face is either a planar cap perpendicular to $\mathbf{a}$, a meridian end-face whose supporting plane contains the axis, or a surface of revolution sharing that axis.
A frame that fails this check is discarded before profile reconstruction.

\textbf{Quotient-space profile reconstruction.}
For each valid frame $A$, a projection $\pi_A$ eliminates the sweep direction,
mapping the boundary curves of $F_i$ into a common plane.
For a translation frame $(\mathbf{d})$, $\pi_{\mathbf{d}}(x) = x - (x \cdot \mathbf{d})\,\mathbf{d}$
projects orthogonally onto the plane perpendicular to $\mathbf{d}$.
For a rotation frame $(c, \mathbf{a})$, $\pi_{c,\mathbf{a}}(x) = (r(x),\, z(x))$
maps to the meridian half-plane, where
$r(x) = \|(x{-}c) - ((x{-}c){\cdot}\mathbf{a})\,\mathbf{a}\|$
and $z(x) = (x{-}c){\cdot}\mathbf{a}$ are the radial and axial coordinates.
The projected curves form a planar boundary graph, which is processed into
closed loops and classified by planar containment into outer loops $\{O_q\}$
and inner loops $\{H_{q,h}\}$ representing holes, yielding
$P = \bigcup_q \bigl(O_q \setminus \bigcup_h H_{q,h}\bigr)$.

\textbf{Interval inference.}
For a translation frame, the depth interval $I=\bigl[\min_{x \in F_i} x\cdot\mathbf{d},\; \max_{x \in F_i} x\cdot\mathbf{d}\bigr]$ is determined by cap faces at the two extreme depth levels.
If additional cap faces appear at interior depths, $F_i$ spans multiple
operations and the candidate is rejected.
For a rotation frame, the angular interval $[\theta_0, \theta_0 + \Delta\theta]$
is read from the meridian end-faces of $F_i$; a full revolution
$\Delta\theta = 2\pi$ is assumed only when no partial-angle evidence contradicts it.
The complete procedure is summarized in Algorithm~\ref{alg:sweep-recovery}, with additional implementation details provided in Appendix~B.

\begin{algorithm}[t]
\caption{Sweep Recovery from Face Proposal}
\label{alg:sweep-recovery}
\begin{algorithmic}[1]
\State \textbf{Input:} face proposal $F_i$
\State \textbf{Output:} operation $\hat{o}_i$, or $\emptyset$
\State $\Gamma \leftarrow$ boundary evidence of $F_i$
\State $\triangleright$ \textit{for translational frame $(\mathbf{d})$ or rotational frame $(c, \mathbf{a})$}
\For{each frame $A$ inferred from $\Gamma$}
    \State $\triangleright$ \textit{if faces in $F_i$ admit coherent roles under $A$}
    \If{$\neg\,\mathrm{FrameValid}(F_i, A)$} \textbf{continue} \EndIf
    \State $\triangleright$ \textit{reduce 3D boundary curves to the profile plane $A$}
    \State $P \leftarrow \mathrm{RecoverProfile}(\pi_A(\Gamma))$
    \State $\triangleright$ \textit{determine sweep extent from cap evidence in $\Gamma$}
    \State $I \leftarrow \mathrm{Interval}(\Gamma, A)$;\quad $G \leftarrow \bigcup_{t \in I} \Phi_t^A(P)$
    \State $\triangleright$ \textit{accept if swept boundary covers every face of $F_i$}
    \If{$\mathrm{Coverage}(G, F_i) = 1$} \Return $(A, P, I)$ \EndIf
\EndFor
\State \Return $\emptyset$
\end{algorithmic}
\end{algorithm}
\vspace{-3mm}

%% file: Sections/Experiment.tex
\section{Experiments}

We conduct comprehensive experiments on multiple CAD datasets, evaluating
ReFT against state-of-the-art methods from both learning-based and
geometry-optimization-based paradigms to demonstrate its effectiveness.

\subsection{Experimental Setups}

\textbf{Datasets.}
ReFT is trained on the FutureCAD dataset~\cite{futurecad}, with unsupported
operation types (fillet, chamfer, and shell) filtered from construction sequences.
Generalization is evaluated on the held-out test sets of
DeepCAD~\cite{Wu2021DeepCADAD} and Fusion360~\cite{fusion360}.

\textbf{Implementation Details.}
ProposalNet uses frozen BrepGen~\cite{brepgen} VAE encoders for geometry encoding and 6 coedge message-passing layers for topology encoding, followed by a 6-layer Transformer ($d=512$, 8 heads). The VAE encoders are adapted with LoRA ($r=32$) and optimized with AdamW (lr $10^{-4}$). Inference uses $k$NN sparsification ($k=32$) and greedy correlation clustering. Detailed settings are provided in Appendix~A.

\textbf{Metrics.}
(1) \textbf{IoU} measures volumetric overlap computed with OpenCASCADE.
(2) \textbf{CD} follows the implementation of~\cite{text2cad}.
(3) \textbf{IR} measures the fraction of invalid reconstructions.
(4) \textbf{Time} denotes the average reconstruction time per sample.
Additional metrics are described in the corresponding experiments and Appendix~C.

\textbf{Baselines.}
We compare against methods spanning three input modalities.
For B-Rep inputs, \textbf{ZoneGraph}~\cite{Xu2021ZoneGraphs} recovers CAD
sequences via spatial zone-graph search;
\textbf{Brep2Seq}~\cite{Brep2Seq} uses a hierarchical sequence decoder; and
\textbf{CADParser}~\cite{CADParser} applies sequence modeling over B-Rep.
\textbf{PS-CAD}~\cite{PSCAD} reconstructs
sketch-and-extrude sequences from point clouds.
\textbf{CADFit}~\cite{CADFit} performs optimization-based reconstruction from
meshes, and \textbf{Cadrille}~\cite{cadrille} generates CadQuery programs from
point clouds.
\textbf{D$^{2}$CSG}~\cite{D2CSG} recovers CSG trees from meshes
and serves as a reference for geometric fidelity, as its representation does not support parametric editing.
Among these methods, only CADParser, CADFit, and Cadrille support revolve operations; others are evaluated on extrude-only samples.

\input{Tables/MainResult}

\subsection{Reconstruction Fidelity}
\textbf{Main comparison.}
Table~\ref{tab:main} demonstrates that ReFT achieves substantially higher reconstruction fidelity than existing methods, both on the in-distribution FutureCAD benchmark and under distribution shifts to DeepCAD and Fusion360. ReFT obtains IoUs of 99.44\%, 99.78\%, and 99.08\%, respectively, while also achieving the lowest Chamfer Distance on all three datasets. On FutureCAD, the strongest competing B-Rep method, ZoneGraph, reaches 90.02\% IoU, whereas ReFT improves this result by 9.42 percentage points and reduces the Chamfer Distance from 3.35 to 0.52. This gain is accompanied by a markedly lower Invalid Ratio of 0.04\%, compared with 0.68\% for ZoneGraph, indicating that the improvement is not obtained at the expense of execution robustness. More importantly, the advantage persists on unseen data distributions: ReFT surpasses the strongest baseline by 4.62 points on DeepCAD and 6.84 points on Fusion360, despite being trained only on FutureCAD. In contrast, sequence-based B-Rep methods degrade severely under distribution shift; for example, Brep2Seq drops to 26.75\% IoU and produces invalid outputs for 34.78\% of Fusion360 samples. Methods operating on point clouds or meshes also remain clearly behind ReFT, even though they have access to densely sampled geometric observations. Taken together, these results suggest that high-fidelity reconstruction depends not only on the amount of observed geometry, but more critically on whether the method can decompose the final boundary into coherent parametric operations and recover their Boolean dependencies.
\input{Figures/IoUvsBRepFace}

\textbf{Generalization to complex shapes.}
Figure~\ref{fig:iouvsbrep} shows IoU trends with respect to B-Rep face count.
While baseline methods consistently degrade as model complexity increases, ReFT remains stable across the full complexity range.
This demonstrates that ReFT scales better to complex shapes, benefiting from recursive residual decomposition that breaks difficult reconstruction cases into simpler subproblems.

\input{Figures/MainExpFigure}

\textbf{Qualitative comparison.}
Figure~\ref{fig:vis_result} presents representative reconstruction results.
Sequence-based methods often fail to preserve fine-grained geometric details,
producing simplified or incomplete shapes.
ZoneGraph achieves reasonable reconstruction on simple cases but struggles
with complex structural details.
In contrast, ReFT consistently recovers more faithful geometries with finer
details and better structural completeness across different shape complexities.

\textbf{Efficiency.}
ReFT reconstructs each FutureCAD sample in 14.39 s, achieving
3$\times$ and over 60$\times$ speedups over ZoneGraph (44.13 s)
and CADFit (943.29 s), respectively.
This demonstrates that ReFT provides a more efficient alternative to
search-based and optimization-based reconstruction methods while
maintaining superior reconstruction fidelity.

\textbf{Error analysis.}
ReFT achieves an IR of 0.04\% on FutureCAD.
The remaining failures come from two sources.
The first is \emph{Boolean kernel instability}: OpenCASCADE fails during Boolean operations, resulting in invalid execution.
The second is \emph{proposal failure}: ProposalNet fails to generate a valid face-group proposal corresponding to the underlying CAD operation, preventing subsequent operation recovery.

\subsection{Structural Quality and Modeling Intent}
\label{sec:structural}

\input{Tables/FeatureLevelResult}
\input{Tables/HumanEvaluation}

High geometric fidelity does not necessarily imply a meaningful
construction history, since different programs may produce nearly
identical final solids. We therefore evaluate both operation-level
alignment with reference features and the practical quality of the
recovered program structure.

\textbf{Feature-level alignment.}
Table~\ref{tab:feature_level} compares recovered operations
with ground-truth feature solids using Hungarian matching.
We report instance-level Precision, Recall, and F1, together with the
parameter error and profile Chamfer Distance of matched operations.
ReFT achieves the best performance across all metrics, improving F1
from 50.73 for ZoneGraph to 66.12.
Its Recall of 73.61 indicates that most reference features are
successfully recovered, while the lower Precision of 60.02 suggests
that some predicted operations remain unmatched.
For matched features, ReFT reduces the parameter error from 0.91\% to
0.21\% and obtains the lowest profile Chamfer Distance of 0.044.
These results show that ReFT's geometric advantage extends to the
recovery of individual operations and their parameters, despite the
absence of direct feature-tree supervision.

\textbf{Human evaluation.}
CAD experts further assess 100 stratified test models on a 1--5 Likert
scale along three dimensions:
\emph{Partition}, measuring the coherence of the feature decomposition;
\emph{Editability}, measuring support for feature-level modification;
and \emph{Overall}, measuring the plausibility of the recovered
construction history.
Methods are anonymized and presented in randomized order.
As shown in Table~\ref{tab:he}, ReFT achieves the highest scores for
Partition, Editability, and Overall.
Compared with the non-recursive variant, recursion improves
Editability from 4.1 to 4.7, while Partition increases from 4.3 to 4.5.
This larger gain in Editability indicates that recursive Boolean
organization contributes primarily to the usability of the recovered
program, beyond identifying plausible individual features.
Moreover, Cadrille receives a relatively high Editability score (4.1)
but a much lower Partition score (2.9), suggesting that executable code
alone does not guarantee a structurally coherent feature decomposition.
Together, these results show that ReFT combines accurate feature
recovery with a more plausible and editable structure.

\vspace{-1mm}
\subsection{Ablation Studies}

\input{Tables/Ablation}
\input{Tables/ProposalNet}

\textbf{Framework ablations.}
Table~\ref{tab:ablation} validates the main components of ReFT.
Removing recursion decreases IoU from 99.44\% to 97.14\%, increases
IR from 0.04\% to 0.95\%, and requires more runtime, demonstrating
that residual decomposition improves reconstruction accuracy,
robustness, and efficiency.
Performance also increases consistently with recursion depth, from
88.01\% IoU at depth 1 to 94.55\% at depth 2 and 99.44\% for the full
model, highlighting the importance of recursively resolving nested
geometric residuals.
Replacing ProposalNet with CADOpsNet reduces IoU to 97.32\%
and worsens CD, runtime, and IR, showing that accurate face proposals
are important for reliable operation recovery.

\textbf{ProposalNet component ablations.}
As shown in Table~\ref{tab:proposalnet}, the full ProposalNet achieves
the best face-grouping performance with an F1 of 87.77. It also attains 97.36\% foreground precision and 98.71\% recall,
showing that it reliably filters out cut/background faces before
instance clustering.
Removing the VAE geometry encoding and topology-aware message passing
reduces F1 to 80.69 and 82.83, respectively, indicating that
fine-grained surface geometry and B-Rep connectivity provide
complementary cues for identifying operation instances.
ProposalNet also outperforms CADOpsNet by 10.82 F1 points, confirming
the effectiveness of combining dual-view geometry encoding with
topological context.

%% file: Tables/MainResult.tex
\begin{table*}[!ht]
\centering
\setlength{\tabcolsep}{3pt}
\resizebox{0.97\textwidth}{!}{\begin{tabular}{l c c cccc c cccc c cccc}
\toprule[.92pt]

\multirow{2}{*}{Methods}
& \multirow{2}{*}{Input}
&
& \multicolumn{4}{c}{\textbf{FutureCAD}}
&
& \multicolumn{4}{c}{\textbf{DeepCAD (OOD)}}
&
& \multicolumn{4}{c}{\textbf{Fusion 360 (OOD)}}
\\

\cmidrule[.92pt](lr){4-7}
\cmidrule[.92pt](lr){9-12}
\cmidrule[.92pt](lr){14-17}

&
&
&
IoU$\uparrow$
& CD$\downarrow$
& Time (s)$\downarrow$
& IR (\%)$\downarrow$
&
&
IoU$\uparrow$
& CD$\downarrow$
& Time (s)$\downarrow$
& IR (\%)$\downarrow$
&
&
IoU$\uparrow$
& CD$\downarrow$
& Time (s)$\downarrow$
& IR (\%)$\downarrow$
\\

\midrule

PS-CAD
& \textit{Points}
&
& 64.28 & 4.16 & 15.79 & 2.01
&
& 73.74 & 1.47 & 11.45 & 1.72
&
& 60.33 & 4.62 & 14.54 & 4.50
\\

Cadrille
& \textit{Points}
&
& 82.19 & \underline{0.85} & \underline{0.93} & \underline{0.49}
&
& 89.88 & \underline{0.57} & \underline{0.72} & \underline{0.32}
&
& 82.82 & \underline{0.59} & \underline{0.79} & \underline{0.20}
\\

D$^{2}$CSG
& \textit{Mesh}
&
& 81.50 & 1.94 & 224.83 & 2.27
&
& 87.31 & 0.76 & 281.63 & 0.84
&
& 85.34 & 0.79 & 290.60 & \textbf{0.19}
\\

CADFit
& \textit{Mesh}
&
& 85.40 & 4.62 & 943.29 & 0.89
&
& \underline{95.16} & 3.99 & 472.91 & 0.53
&
& \underline{92.24} & 9.48 & 514.67 & 0.78
\\

ZoneGraph
& \textit{B-Rep}
&
& \underline{90.02} & 3.35 & 44.13 & 0.68
&
& 91.99 & 2.80 & 33.97 & 0.73
&
& 90.86 & 2.38 & 36.21 & 0.44
\\

CADParser
& \textit{B-Rep}
&
& 44.63 & 31.06 & 1.61 & 6.19
&
& 53.56 & 28.84 & 1.48 & 4.52
&
& 50.90 & 18.32 & 1.84 & 5.88
\\

Brep2Seq
& \textit{B-Rep}
&
& 53.50 & 12.69 & \textbf{0.75} & 15.93
&
& 67.03 & 7.72 & \textbf{0.27} & 13.32
&
& 26.75 & 38.38 & \textbf{0.26} & 34.78
\\

\midrule

\textit{ReFT} (Ours)
& \textit{B-Rep}
&
& \textbf{99.44} & \textbf{0.52} & 14.39 & \textbf{0.04}
&
& \textbf{99.78} & \textbf{0.39} & 4.76 & \textbf{0.02}
&
& \textbf{99.08} & \textbf{0.34} & 16.78 & 0.23
\\

\bottomrule[.92pt]

\end{tabular}}
\vspace{-2mm}
\caption{
Reconstruction results on FutureCAD and OOD generalization to DeepCAD and Fusion360. We report IoU (\%), CD, reconstruction time, and Invalid Ratio (IR). Bold and underline indicate the best and second-best results.
}
\vspace{-4.5mm}
\label{tab:main}

\end{table*}

%% file: Figures/IoUvsBRepFace.tex
\begin{figure}
\centering
\includegraphics[width=.95\linewidth]{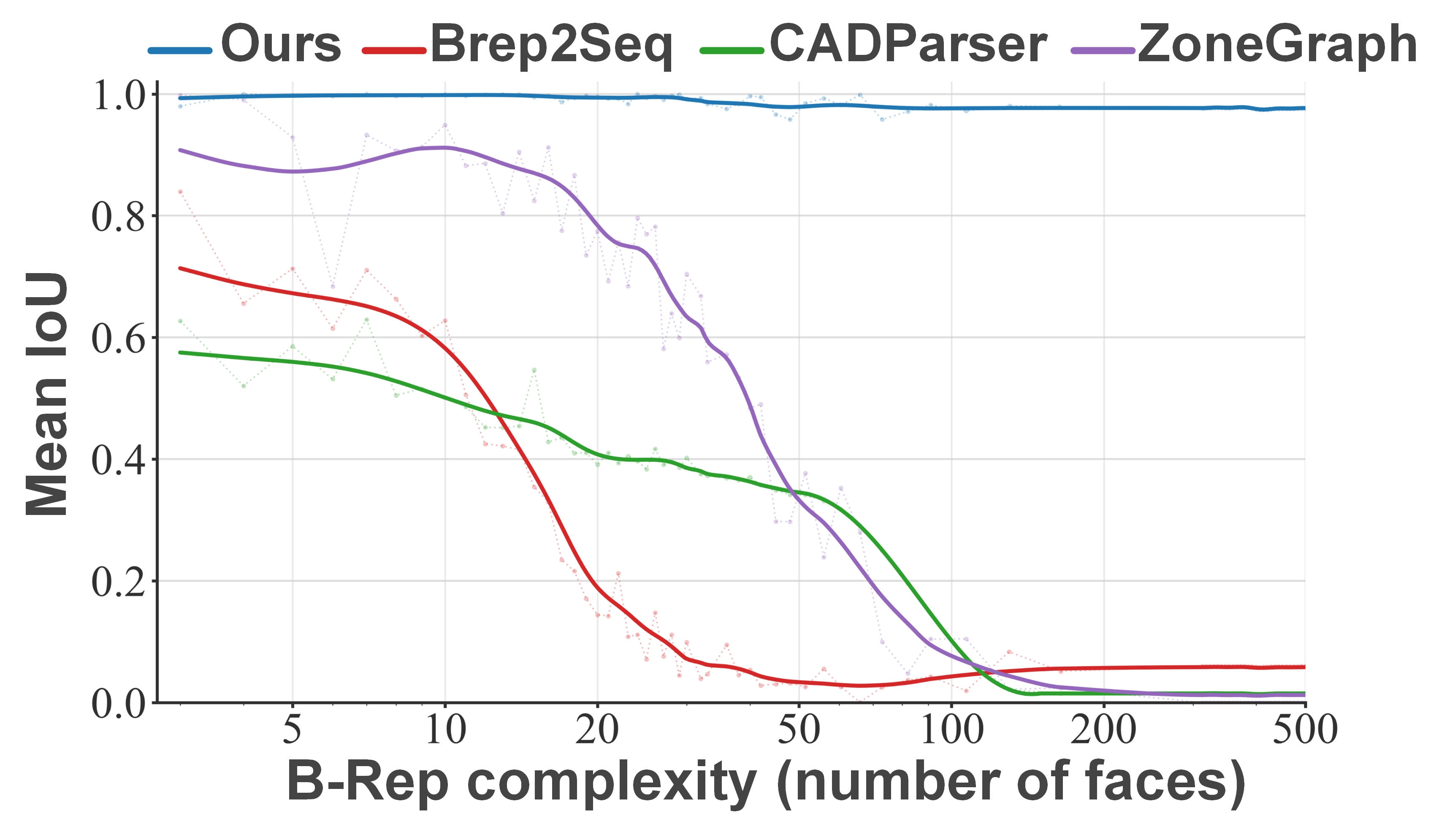}
\vspace{-3mm}
\caption{
Reconstruction fidelity vs. model complexity measured by B-Rep face count.
}
\vspace{-4mm}
\label{fig:iouvsbrep}
\end{figure}

%% file: Figures/MainExpFigure.tex
\begin{figure*}
\centering
\includegraphics[width=.98\textwidth]{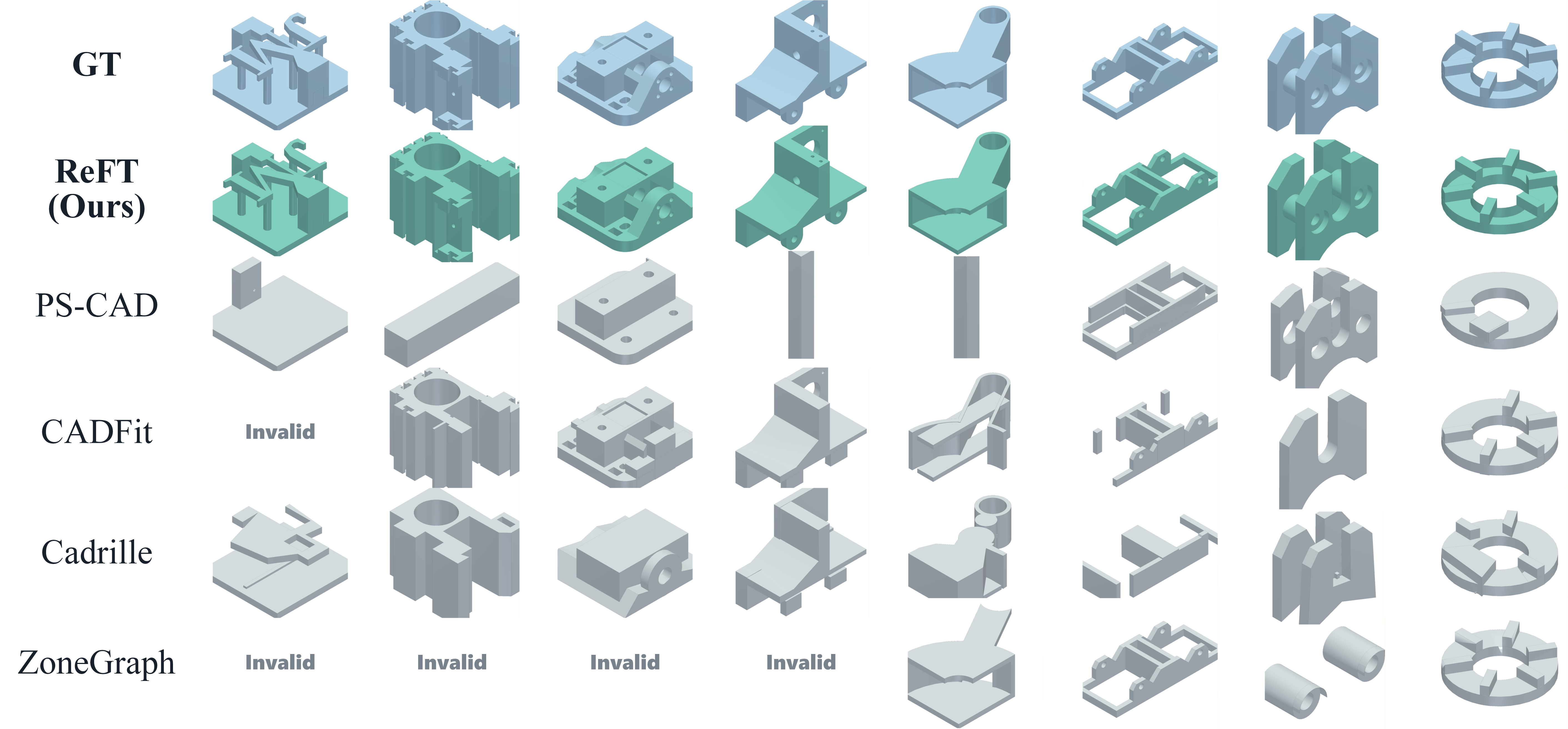}
\vspace{-2mm}
\caption{
Qualitative comparison on the FutureCAD dataset. We compare ReFT with representative baselines on input B-Rep models. ReFT achieves more faithful reconstruction of complex geometric structures and preserves fine-grained shape details. Additional visualizations, including recovered feature trees, are provided in Appendix~D.
}
\vspace{-5mm}
 \label{fig:vis_result}
\end{figure*}

%% file: Tables/FeatureLevelResult.tex
\begin{table}
\centering
\setlength{\tabcolsep}{6pt}
\resizebox{.95\columnwidth}{!}{\begin{tabular}{l ccccc}
\toprule[.92pt]

Methods
& Prec$\uparrow$
& Rec$\uparrow$
& F1$\uparrow$
& Param Error (\%)$\downarrow$
& Profile CD$\downarrow$
\\

\midrule

ZoneGraph
& \underline{49.02}
& \underline{52.55}
& \underline{50.73}
& \underline{0.91}
& \underline{0.048}
\\

CADParser
& 22.20
& 21.74
& 21.97
& 6.37
& 0.060
\\

Brep2Seq
& 26.23
& 25.68
& 25.95
& 4.72
& 0.059
\\

\textit{ReFT} (Ours)
& \textbf{60.02}
& \textbf{73.61}
& \textbf{66.12}
& \textbf{0.21}
& \textbf{0.044}
\\

\bottomrule[.92pt]

\end{tabular}}
\vspace{-3mm}
\caption{
Feature-level alignment with ground-truth operations on FutureCAD. Recovered features are matched to ground-truth features via Hungarian matching (IoU $\geq 0.7$) and evaluated by instance-level and geometric metrics.
}
\vspace{-4mm}
\label{tab:feature_level}

\end{table}

%% file: Tables/HumanEvaluation.tex
\begin{table}[t]
\centering
\setlength{\tabcolsep}{4pt}
\resizebox{.8\columnwidth}{!}{\begin{tabular}{l ccc}
\toprule[.92pt]

Methods
& Partition$\uparrow$
& Editability$\uparrow$
& Overall$\uparrow$
\\

\midrule

Cadrille
& 2.9
& 4.1
& 3.1
\\

CADFit
& 3.8
& 3.9
& 3.5
\\

ZoneGraph
& 3.9
& 4.2
& 3.6
\\

\textit{ReFT w/o} Recursion
& 4.3
& 4.1
& 4.2
\\

\textit{ReFT} (Full)
& \textbf{4.5}
& \textbf{4.7}
& \textbf{4.6}
\\

\bottomrule[.92pt]
\end{tabular}}
\vspace{-3mm}
\caption{
Human evaluation by three CAD experts on 100 stratified test models (1--5 Likert scale). ReFT (Full) achieves the highest scores across all evaluation dimensions, indicating better recovery of plausible and editable feature trees.
}
\vspace{-3mm}
\label{tab:he}
\end{table}

%% file: Tables/Ablation.tex
\begin{table}[t]
\centering
\setlength{\tabcolsep}{4pt}
\resizebox{.95\columnwidth}{!}{\begin{tabular}{l cccc}
\toprule[.92pt]

Methods
& IoU$\uparrow$
& CD$\downarrow$
& Time (s)$\downarrow$
& IR (\%)$\downarrow$
\\

\midrule

\textit{w/o} Recursion
& 97.14 & 1.05 & 24.33 & 0.95
\\

\textit{with} CADOpsNet
& 97.32 & 0.96 & 17.92 & 0.20
\\

\textit{max Depth=1}
& 88.01 & 4.04 & 7.86 & 0.04
\\

\textit{max Depth=2}
& 94.55 & 0.76 & 10.47 & 0.04
\\

\textit{ReFT} (Full)
& \textbf{99.44}
& \textbf{0.52}
& \textbf{14.39}
& \textbf{0.04}
\\

\bottomrule[.92pt]
\end{tabular}}
\vspace{-3mm}
\caption{
Framework ablations on FutureCAD. We evaluate variants without recursion, with CADOpsNet~\cite{Dupont2022CADOpsNetJL} proposals, and with different recursion depths.
}
\vspace{-2mm}
\label{tab:ablation}

\end{table}

%% file: Tables/ProposalNet.tex
\begin{table}[t]
\centering
\setlength{\tabcolsep}{4pt}
\resizebox{.8\columnwidth}{!}{\begin{tabular}{l ccc}
\toprule[.92pt]

Methods
& FG Prec.$\uparrow$
& FG Rec.$\uparrow$
& Cluster F1$\uparrow$
\\

\midrule

CADOpsNet
& 94.32 & 96.97 & 76.95
\\

\textit{w/o} VAE
& 94.47 & 97.56 & 80.69
\\

\textit{w/o} Topo.
& 96.41 & 97.85 & 82.83
\\

\textit{ProposalNet} (Full)
& \textbf{97.36} & \textbf{98.71} & \textbf{87.77}
\\

\bottomrule[.92pt]
\end{tabular}}
\vspace{-3mm}
\caption{
ProposalNet evaluation and ablations on FutureCAD.
Foreground Precision and Recall measure the classification of non-cut faces against cut/background faces, while Cluster F1 evaluates the resulting
operation-instance grouping of foreground faces.
}
\label{tab:proposalnet}
\vspace{-5mm}
\end{table}

%% file: Sections/Conclusion.tex
\section{Conclusion}

We presented ReFT, a recursive framework for recovering executable
parametric feature trees directly from B-Rep models. By combining
B-Rep feature proposals with sweep-based operation recovery and
residual-driven tree construction, ReFT reconstructs both accurate
geometry and explicit additive--subtractive feature relationships.
Experiments on multiple datasets demonstrate strong
reconstruction fidelity, cross-dataset generalization, and execution
robustness, while feature-level and human evaluations confirm that the
recovered programs are structurally coherent and editable.
These results demonstrate the effectiveness of recursive feature-tree reconstruction for accurate and editable CAD recovery.

%% file: Appendix/Overview.tex
\section{Overview}

This appendix provides additional details omitted
from the main paper. Section A presents implementation details
of ProposalNet. Section B provides additional details of the
sweep-based operation recovery procedure. Section C describes
the evaluation protocols and metric computation. Section D presents additional qualitative results, including
reconstruction examples and recovered feature trees, as shown in
Figures~\ref{fig:supp1}--\ref{fig:supp6}.

\section{A. Implementation Details}
\label{sec:supp_proposalnet_impl}

ProposalNet operates on B-Rep solids represented by face attributes, edge attributes,
BrepGen-format geometry grids, and coedge topology. Each face is supervised with an
operation-instance label. Faces produced by cut operations are assigned the label $-1$
and are treated as background during training and inference. The main architectural
and training hyperparameters are summarized in Table~\ref{tab:proposalnet_hparams}.

\paragraph{Architecture.}
The geometry branch uses pretrained BrepGen surface and edge VAE encoders. The VAE
backbones are frozen, while LoRA adapters are inserted into the encoders to allow
task-specific adaptation. Surface grids of size $32 \times 32 \times 3$ and edge
grids of size $32 \times 3$ are encoded into latent geometry descriptors, which are
projected to the shared hidden dimension $d=512$. In parallel, explicit face and edge
attributes are encoded with MLPs. The VAE descriptor and attribute descriptor are
combined using a learned gated fusion module for each face and edge.

The topology branch follows the BRepNet-style coedge message-passing design. For each
coedge, the initial coedge token is obtained from the concatenation of its incident
face and edge embeddings. Each message-passing layer gathers neighboring face, edge,
and coedge tokens through fixed winged-edge kernels, applies a shared MLP, and pools
the resulting coedge activations back to faces and edges. We use 6 such topology
layers.

The resulting face and edge tokens are concatenated and processed by a 6-layer
Transformer with entity-type embeddings and spatial positional encodings. The
Transformer uses hidden size $d=512$, 8 attention heads, RMS normalization, SwiGLU
feed-forward blocks, dropout 0.1, and geometry-biased self-attention. Only face tokens
are used by the prediction heads.

\begin{table}[t]
\centering
\caption{Main hyperparameters of ProposalNet.}
\label{tab:proposalnet_hparams}
\begin{tabularx}{\columnwidth}{lX}
\toprule
Item & Setting \\
\midrule
Hidden dimension & 512 \\
Transformer layers / heads & 6 / 8 \\
Topology message-passing layers & 6 \\
Coedge kernel sizes & $n_f=2$, $n_e=5$, $n_c=6$ \\
VAE adaptation & LoRA, rank 32, alpha 16, dropout 0.05 \\
Dropout & 0.1 \\
Optimizer & AdamW \\
Learning rate / weight decay & $10^{-4}$ / $10^{-2}$ \\
Warmup steps & 100 \\
Batch size & 32 \\
Max sampled pairs per solid & 8192 \\
Foreground loss weight & 0.25 \\
Affinity / foreground threshold & 0.5 / 0.5 \\
Dense inference limit & 256 faces \\
Sparse inference & $k$NN, $k=32$ \\
\bottomrule
\end{tabularx}
\end{table}

\paragraph{Prediction heads and losses.}
ProposalNet has two output heads. The main head predicts pairwise face affinity
$A_{ij}=P(y_i=y_j)$ for two non-background faces. Given face tokens $h_i$ and $h_j$,
the pair representation is
\[
    [h_i+h_j,\ |h_i-h_j|,\ h_i \odot h_j],
\]
which is passed to an MLP classifier. The auxiliary foreground head predicts whether
a face belongs to any non-cut operation. Pairwise affinity loss ignores all faces with
label $-1$; these faces are supervised only by the foreground/background loss. The
training objective is
\[
    \mathcal{L}
    =
    \mathcal{L}_{\mathrm{aff}}
    + 0.25\,\mathcal{L}_{\mathrm{fg}},
\]
where both terms are binary cross-entropy losses. For efficiency, we sample at most
8192 face pairs per solid during training, with a negative-to-positive ratio of 3:1.
A dynamic positive weight is used for the affinity loss and capped at 20.

\paragraph{Inference.}
At inference time, faces whose foreground probability is below 0.5 are filtered as
background. For the remaining faces, pairwise affinity scores are converted into
signed edge weights by subtracting the affinity threshold 0.5. When the number of
foreground faces is at most 256, all face pairs are evaluated. For larger solids, we
use $k$NN sparsification with $k=32$ in the normalized face-token space. Clusters are
initialized as singletons and greedily merged when the average signed affinity between
two clusters is positive, yielding an unknown number of operation proposals without
requiring a predefined cluster count.

%% file: Appendix/Recovery.tex
\section{B. Sweep-based Operation Recovery Details}

\subsection{Detailed Extrusion Recovery}
\label{sec:supp-extrusion-recovery}

Let $F=\{f_k\}_{k=1}^{N}$ be a proposal of trimmed B-rep faces.
Extrusion recovery seeks a unit direction $\mathbf d$, a planar profile $P$,
and an interval $[t_{\min},t_{\max}]$ such that
\begin{equation}
    G_{\mathrm{ext}}
    =\bigcup_{t\in[t_{\min},t_{\max}]}(P+t\mathbf d)
    \label{eq:supp-extrude-solid}
\end{equation}
covers all observed faces.  These quantities are inferred directly from the
analytic surfaces and trim curves in $F$, without constructing volumetric
cells.

\textbf{Direction and face roles.}
Candidate directions are obtained from planar-face normals, axes of
translation-invariant surfaces, and cross products of non-parallel planar
normals.  Directions that differ only by sign are treated as equivalent.
For a candidate $\mathbf d$, each planar face is assigned one of two roles:
\begin{equation}
 \mathrm{role}(f;\mathbf d)=
 \begin{cases}
  \mathrm{cap},  & |\mathbf n_f^\top\mathbf d|\approx 1,\\
  \mathrm{side}, & |\mathbf n_f^\top\mathbf d|\approx 0.
 \end{cases}
 \label{eq:supp-extrude-roles}
\end{equation}
A cylindrical or surface-of-extrusion face is a side only when its axis is
parallel to $\mathbf d$.  A direction is rejected if an observed face admits
neither role.  This global role assignment prevents a direction supported by
only a small subset of faces from being accepted.

\textbf{Sweep interval.}
The depth interval is recovered by projecting the proposal onto $\mathbf d$:
\begin{equation}
 t_{\min}=\min_{\mathbf x\in F}\mathbf x^\top\mathbf d,
 \qquad
 t_{\max}=\max_{\mathbf x\in F}\mathbf x^\top\mathbf d.
 \label{eq:supp-extrude-depth}
\end{equation}
Cap faces are grouped by their projected position.  A valid one-step
extrusion has at most two cap levels, located at the two interval extremes.
Additional interior levels indicate multiple extrusion depths and reject the
candidate.

\textbf{Profile quotient.}
An orthonormal frame
$(\mathbf o,\mathbf e_x,\mathbf e_y,\mathbf d)$ is placed at $t_{\min}$.
Trim curves are projected along $\mathbf d$ into the
$(\mathbf e_x,\mathbf e_y)$ plane.  Their geometric types are preserved when
possible: straight curves become lines, circular curves become arcs or
circles, and general curves retain their ordered free-form representation.
Duplicate projected segments are merged, after which endpoint adjacency
produces a planar boundary graph.  Closed graph cycles and full circles form
profile loops.  Loop containment determines material parity: even-depth loops
are outer boundaries and odd-depth loops are holes.

\textbf{Cap correspondence and holes.}
All available trim curves are first projected into the profile plane, as
described by the quotient-space reconstruction in the main paper.  During
planar graph assembly, lateral evidence is given structural priority, while
cap-derived loops are retained only when they are consistent across the sweep
interval.
A low-cap loop and a high-cap loop are matched only when they
have the same containment depth and agree in projected area, extent, and
boundary distance.  An inner loop is interpreted as a through hole only when
it is matched at both interval extremes and lies inside a retained outer
component.  Unmatched cap loops are excluded from $P$.

Correspondence must also respect the containment tree.  A matched inner loop
is retained only when its enclosing outer loop, and every intermediate
ancestor, has a compatible match.  This prevents a locally similar curve from
being attached to the wrong disconnected component.  Profile topology is
therefore determined jointly by lateral connectivity and two-sided cap
agreement, rather than by curve similarity alone.

The resulting profile is converted into one or more planar faces and swept
over $t_{\max}-t_{\min}$ using an OCC prism operation.  Disconnected outer
components remain separate solids in a compound.  When the primary side quotient is incomplete, alternative profiles are
enumerated in a deterministic preference order.  Each generated result is
checked using Algorithm~\ref{alg:supp-executable-selection}, and the first certified
candidate is returned.

\begin{algorithm}[t]
\caption{Direct Extrusion Recovery}
\label{alg:supp-direct-extrusion}
\small
\begin{algorithmic}[1]
\State \textbf{Input:} face proposal $F$
\State \textbf{Output:} extrusion $(\mathbf d,P,I)$, or $\emptyset$
\State $\mathcal D\leftarrow\mathrm{DirectionCandidates}(F)$
\For{each sign-invariant $\mathbf d\in\mathcal D$ in preference order}
    \State $(C,S,V)\leftarrow\mathrm{ClassifyFaces}(F,\mathbf d)$
    \If{$V\neq\emptyset$} \textbf{continue} \EndIf
    \State $I=[t_0,t_1]\leftarrow\mathrm{ProjectionRange}(F,\mathbf d)$
    \If{$C$ contains more than two cap levels} \textbf{continue} \EndIf
    \State $\mathcal L_S\leftarrow\mathrm{ProjectedLoops}(S,\mathbf d)$
    \State $\mathcal L_0\leftarrow\mathrm{ProjectedLoops}(C_{t_0},\mathbf d)$
    \State $\mathcal L_1\leftarrow\mathrm{ProjectedLoops}(C_{t_1},\mathbf d)$
    \State $M\leftarrow\mathrm{MatchCapLoops}(\mathcal L_0,\mathcal L_1)$
    \State $P\leftarrow\mathrm{AssembleProfile}(\mathcal L_S,M)$
    \State $G\leftarrow\mathrm{Prism}(P,\mathbf d,t_1-t_0)$
    \If{$\mathrm{ExecutableCertificate}(G,F)$}
    \State \Return $(\mathbf d,P,I)$
\EndIf
\EndFor
\State \Return $\emptyset$
\end{algorithmic}
\end{algorithm}

\subsection{Detailed Revolution Recovery in Quotient Space}
\label{sec:supp-revolution-recovery}

Revolution recovery seeks an axis $(\mathbf c,\mathbf a)$, a meridian profile
$P$, a start angle $\theta_0$, and an extent $\Delta\theta$.  The generated
solid is
\begin{equation}
\begin{split}
 G_{\mathrm{rev}}
 &=\bigcup_{\theta\in[\theta_0,\theta_0+\Delta\theta]}
   \Phi_\theta^{\mathrm{rev}}(P),\\
 \Phi_\theta^{\mathrm{rev}}(\mathbf x)
 &=\mathbf c+R_{\mathbf a}(\theta)(\mathbf x-\mathbf c).
\end{split}
\label{eq:supp-revolve-solid}
\end{equation}

\textbf{Axis inference.}
Axis witnesses are extracted from cylinders, cones, tori, spheres, and generic
surfaces of revolution.  Witnesses are grouped by parallel direction and
coincident supporting line.  A one-step revolution must produce exactly one
coaxial group containing every analytic witness; inconsistent groups are
rejected instead of being searched combinatorially.  Plane-only proposals do
not determine an axis.  For spherical proposals, the axis passes through the
sphere center and its direction is fixed by compatible cap evidence when that
evidence is available.

With an inferred axis, planar cap faces whose normals are parallel to
$\mathbf a$ and curved lateral faces sharing the inferred axis participate in
the frame-consistency test.  Planes containing the axis, when present, are
handled separately by interval inference as meridian end evidence for a
partial revolution.  Other planes that are incompatible with the inferred
frame reject the candidate.

\textbf{Curve-aware quotient profile.}
Each point is mapped to the meridian coordinates
\begin{equation}
 z(\mathbf x)=(\mathbf x-\mathbf c)^\top\mathbf a,
 \qquad
 r(\mathbf x)=
 \left\|(\mathbf x-\mathbf c)-z(\mathbf x)\mathbf a\right\|.
 \label{eq:supp-rz-map}
\end{equation}
The quotient representation preserves generating-curve geometry.  Lines,
circular arcs, circles, and free-form generators are retained as such rather
than uniformly discretized into polylines.  This distinction is essential for
spheres and tori, for which revolving a polygonal approximation would produce
a different analytic boundary.

When a generating curve crosses the rotation axis, a signed radial coordinate
is used temporarily to preserve its orientation and connectivity.  The final
profile is then restricted to one meridian half-plane: negative-radius
components are reflected, while an axis-crossing closed curve is represented
by the corresponding axis-to-axis arc.  This avoids duplicating material when
the same meridian geometry appears on both sides of the axis.

STEP export may split one carrier surface into several trimmed faces.  Edges
shared by fragments of the same carrier are internal segmentation artifacts
and are removed.  The generator of an analytic lateral surface is preferred
to duplicated trim edges, while disk caps and meridian faces contribute only
the radial or axial intervals needed to close the quotient profile.

\textbf{Closure and loop grouping.}
Projected generators form a graph in the $(r,z)$ plane.  Open components are
closed using axis, radial, or axial segments consistent with their dangling
endpoints.  When two orthogonal closures are possible, the shorter closure
that does not extend beyond observed cap evidence is selected.  The completed
graph must consist of closed cycles.  Containment then groups each outer loop
with its first-level inner loops, yielding one or more planar profile regions.

\textbf{Angular interval.}
Two meridian end planes provide direct evidence of a partial revolution.  They
define a smaller angular span and its complement, both of which are tested
because the plane pair alone does not determine the swept side.  In the
absence of meridian planes, a full-period coaxial boundary establishes a
$2\pi$ revolution; otherwise a consistent trimmed angular span of the lateral
faces is used.  A full revolution is assumed only when no partial-angle
evidence exists.  For every partial candidate, the reconstructed solid is
rotated about the inferred axis to align its profile-plane gauge with the
recovered start angle $\theta_0$.

Each quotient region is converted to a planar OCC face and revolved about the
axis.  Disconnected regions yield a compound of solids.  Curve-aware profiles are considered before polygonized alternatives.
Feasible angular variants are enumerated in a deterministic preference order,
with stronger boundary evidence and smaller generated volume considered
earlier.

\begin{algorithm}[t]
\caption{Direct Revolution Recovery in Quotient Space}
\label{alg:supp-direct-revolution}
\small
\begin{algorithmic}[1]
\State \textbf{Input:} face proposal $F$
\State \textbf{Output:} $(\mathbf c,\mathbf a,P,\theta_0,\Delta\theta)$, or $\emptyset$
\State $(\mathbf c,\mathbf a)\leftarrow\mathrm{UniqueAnalyticAxis}(F)$
\If{no unique axis exists} \Return $\emptyset$ \EndIf
\State $E\leftarrow\mathrm{QuotientEdges}(F,\mathbf c,\mathbf a)$
\State $E\leftarrow\mathrm{RemoveInternalFragments}(E)$
\State $P\leftarrow\mathrm{CloseAndGroupLoops}(E)$
\State $\Theta\leftarrow\mathrm{OrderedAngularVariants}(F,\mathbf c,\mathbf a)$
\For{each $(\theta_0,\Delta\theta)\in\Theta$}
    \State $G\leftarrow\mathrm{Revolve}(P,\mathbf c,\mathbf a,\Delta\theta)$
    \State $G\leftarrow\mathrm{AlignStartGauge}(G,\theta_0)$
    \If{$\mathrm{ExecutableCertificate}(G,F)$}
    \State \Return $(\mathbf c,\mathbf a,P,\theta_0,\Delta\theta)$
\EndIf
\EndFor
\State \Return $\emptyset$
\end{algorithmic}
\end{algorithm}

\subsection{Executable Certification and Candidate Selection}
\label{sec:supp-executable-certificate}

A recovered frame and profile are accepted only after they generate an
executable solid whose boundary explains the observed proposal.  A frame-only
classification is therefore insufficient.  Target boundary geometry is used
only to infer constructive parameters; no target face, residual solid, or
copied target volume is directly inserted into the generated candidate.

\textbf{Solid validity.}
The OCC sweep must be non-null, contain at least one solid, and pass B-rep
topology validation.  The operation record stores the recovered profile,
frame, interval, and OCC construction parameters, so that the result is tied
to an explicit modeling history rather than to a copied target shape.  The
same parameters are emitted as CadQuery code when supported by the recovered
profile primitives; OCC construction history remains sufficient when such
source emission is unavailable.

\textbf{Observed-boundary coverage.}
The condition $\mathrm{Coverage}(G,F)=1$ in the main-paper
sweep-recovery algorithm is a logical acceptance condition rather than
an exact floating-point equality.  It means
that every non-negligible observed face is explained by the generated
boundary within geometric tolerance.

Let $A_k$ denote the area of an observed face $f_k$, and let
$\partial G$ denote the boundary of a generated candidate.  We write
$d(\mathbf x,\partial G)$ for the point-to-boundary distance and let
$\mathcal C_k(G)\subseteq f_k$ contain the points whose local surface
geometry is compatible with $\partial G$.  The tolerance-aware covered
portion of $f_k$ is
\begin{equation}
\begin{aligned}
 \Omega_k^\varepsilon(G)
 &=
 \bigl\{\mathbf x\in f_k:
 d(\mathbf x,\partial G)\leq\varepsilon\bigr\}
 \\[-2pt]
 &\quad{}\cap \mathcal C_k(G).
\end{aligned}
\end{equation}
Its per-face coverage is
\begin{equation}
 c_k(G)=
 \frac{\operatorname{Area}
 \bigl(\Omega_k^\varepsilon(G)\bigr)}
 {A_k}.
 \label{eq:supp-boundary-coverage}
\end{equation}

Let
\(
F^\star=\{f_k\in F:A_k\geq A_{\min}\}
\)
be the set of non-negligible observed faces, and define
\(
c_{\min}(G,F)=\min_{f_k\in F^\star}c_k(G)
\).
The logical coverage condition is
\begin{equation}
 \mathrm{Coverage}(G,F)
 =
 \mathbf{1}\!\left[
 c_{\min}(G,F)\geq\tau_{\mathrm{face}}
 \right].
 \label{eq:supp-logical-coverage}
\end{equation}
Here, $\mathbf{1}[\cdot]$ is the indicator function.  Thus,
$\mathrm{Coverage}(G,F)=1$ means that every non-negligible observed
face is explained up to numerical tolerance; it does not require exact
arithmetic equality between B-rep entities.

Coverage is directional: every observed face must be explained by the
generated boundary, but every generated face need not be present in the
proposal.  This is necessary because a face proposal may omit a cap or another
part of an otherwise valid sweep.

For nearly coincident analytic revolution faces, directly evaluating the
area of $\Omega_k^\varepsilon(G)$ can be numerically unstable.  In this
case, $c_k(G)$ is estimated using samples drawn from the trimmed parametric
domain and its true boundary curves.  A sample is counted as covered when
it satisfies the same scale-dependent distance and local-geometry
compatibility tests.  This sampling procedure approximates only the
per-face coverage value; it does not replace solid construction or topology
validation.

\textbf{Candidate ordering.}
Candidate frames and profile variants are enumerated in a deterministic
preference order.  Candidates supported by direct structural evidence precede
those requiring weaker boundary completion; extrusion precedes revolution
when both operation families explain the same proposal; and lower-volume
variants precede larger variants within the same evidence class.  The first
candidate that produces a valid OCC solid and satisfies
$\mathrm{Coverage}(G,F)=1$ is returned.  This ordering implements the immediate
return in Algorithm~\ref{alg:sweep-recovery} while preventing a weak or unnecessarily large
candidate from being considered before a stronger one.

\begin{algorithm}[t]
\caption{Executable Certification of Ordered Candidates}
\label{alg:supp-executable-selection}
\small
\begin{algorithmic}[1]
\State \textbf{Input:} face proposal $F$;
\Statex \hspace{\algorithmicindent} ordered candidate list $\mathcal G$
\State \textbf{Output:} selected operation, or $\emptyset$
\For{each $G\in\mathcal G$}
    \If{$G$ is null, contains no solid, or fails OCC validation}
        \State \textbf{continue}
    \EndIf
    \If{$\mathrm{Coverage}(G,F)\neq 1$}
        \State \textbf{continue}
    \EndIf
    \State attach the recovered constructive operation record
    \State \Return $G$
\EndFor
\State \Return $\emptyset$
\end{algorithmic}
\end{algorithm}

%% file: Appendix/EvaluationDetails.tex
\section{C. Evaluation Details}

\textbf{Feature-level evaluation.} We evaluate feature recovery on the FutureCAD test set. Ground-truth additive operations are executed individually to obtain feature solids, while the leaf nodes of each recovered CSG tree are treated as predicted feature instances. We compute pairwise volumetric IoU and obtain a one-to-one correspondence using Hungarian matching. A pair is considered successfully matched when its IoU is at least 0.7. Precision, recall, and F1 are calculated at the operation-instance level. For matched pairs, parameter error measures the relative error of the extrusion depth or revolution angle. Profile CD is computed after projecting the profiles onto their respective sketch planes, independently normalizing them, and evaluating the bidirectional squared Chamfer distance. Chamfer, fillet, and shell operations are excluded because the evaluated methods primarily recover sketch-based extrusion and revolution features. All metrics are averaged over the available predictions of each method.

\noindent\textbf{Human evaluation protocol.} Three CAD experts evaluated the structural quality and practical
usability of the recovered feature trees. For each method, 100 test models were uniformly sampled from the evaluation set, resulting in 500 method–model outputs. Every output was independently evaluated by all three experts. To reduce method-related bias, the evaluation interface concealed all method names and identifiers. The experts assigned scores on a five-point Likert scale along three dimensions: Partition, measuring whether the model was decomposed into geometrically and semantically plausible CAD features; Editability, measuring whether the recovered feature tree supported intuitive parameter or feature-level modification without substantial unintended changes; and Overall, measuring the overall plausibility, correctness, and practical usefulness of the reconstruction. A score of 1 denotes very poor or unusable quality, 3 denotes acceptable quality, and 5 denotes excellent quality. The reported values are averaged over all evaluated models and the three experts.

%% file: Appendix/AdditionalQualitativeResults.tex
\section{D. Additional Qualitative Results}

We provide additional qualitative results to further demonstrate
the reconstruction capability of ReFT. As shown in
Figures~\ref{fig:supp1}--\ref{fig:supp6}, ReFT
recovers accurate geometries while producing structured feature
trees with explicit additive and subtractive relationships.
These results further illustrate the ability of ReFT to recover
interpretable parametric CAD programs from B-Rep models.

\input{Appendix/Figures/FigA1}
\input{Appendix/Figures/FigA2}
\input{Appendix/Figures/FigA3}
\input{Appendix/Figures/FigA4}
\input{Appendix/Figures/FigA5}
\input{Appendix/Figures/FigA6}

%% file: Appendix/Figures/FigA1.tex
\begin{figure*}
\centering
\includegraphics[width=.98\textwidth,height=.94\textheight,keepaspectratio]{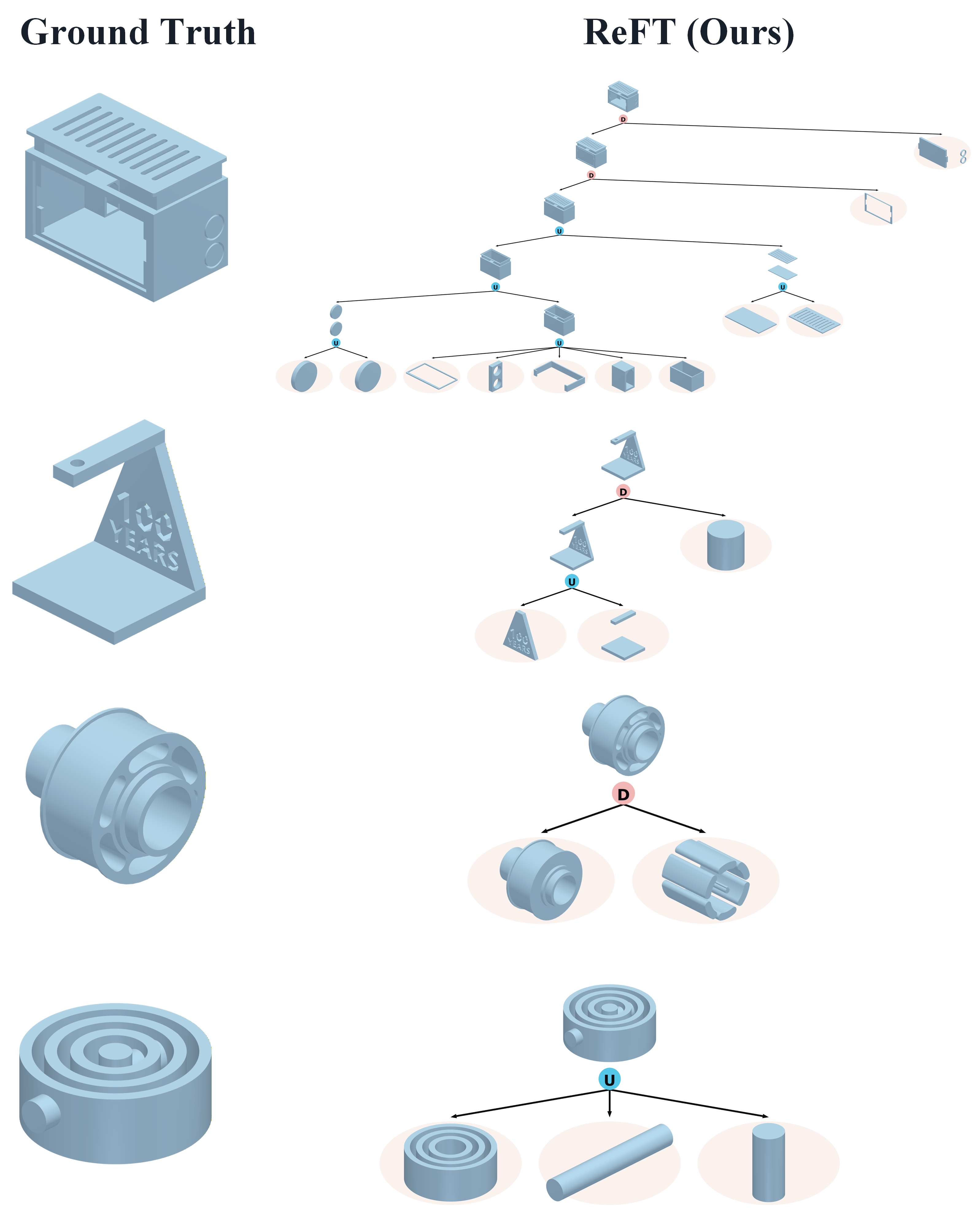}
\caption{Additional qualitative results of ReFT on B-Rep models.
The visualized feature trees demonstrate that ReFT recovers
structured parametric operations with coherent additive and
subtractive feature relationships.}
\label{fig:supp1}
\end{figure*}

%% file: Appendix/Figures/FigA2.tex
\begin{figure*}
\centering
\includegraphics[width=.98\textwidth,height=.94\textheight,keepaspectratio]{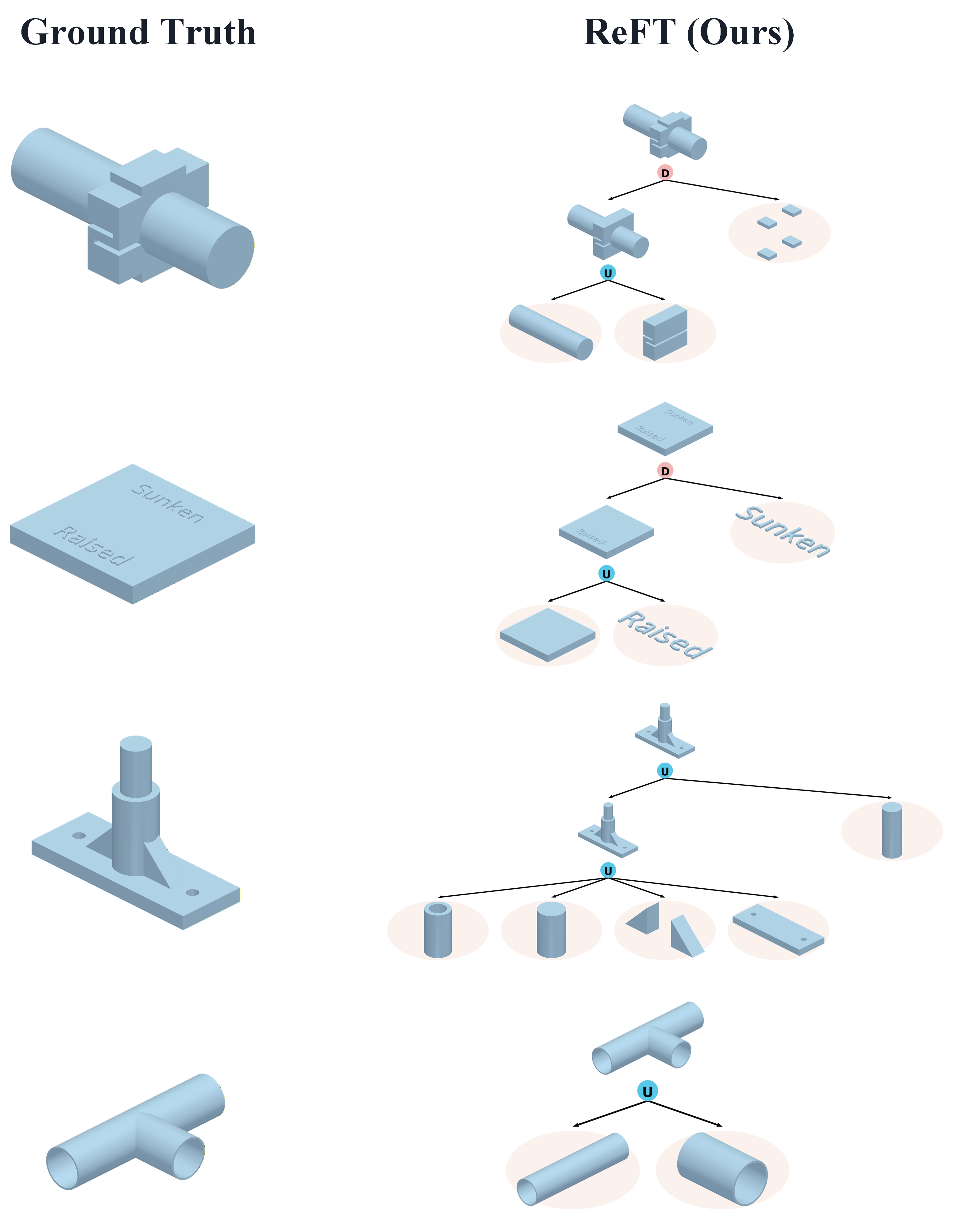}
\caption{Additional qualitative results of ReFT on B-Rep models.
The visualized feature trees demonstrate that ReFT recovers
structured parametric operations with coherent additive and
subtractive feature relationships.}
\label{fig:supp2}
\end{figure*}

%% file: Appendix/Figures/FigA3.tex
\begin{figure*}
\centering
\includegraphics[width=.98\textwidth,height=.94\textheight,keepaspectratio]{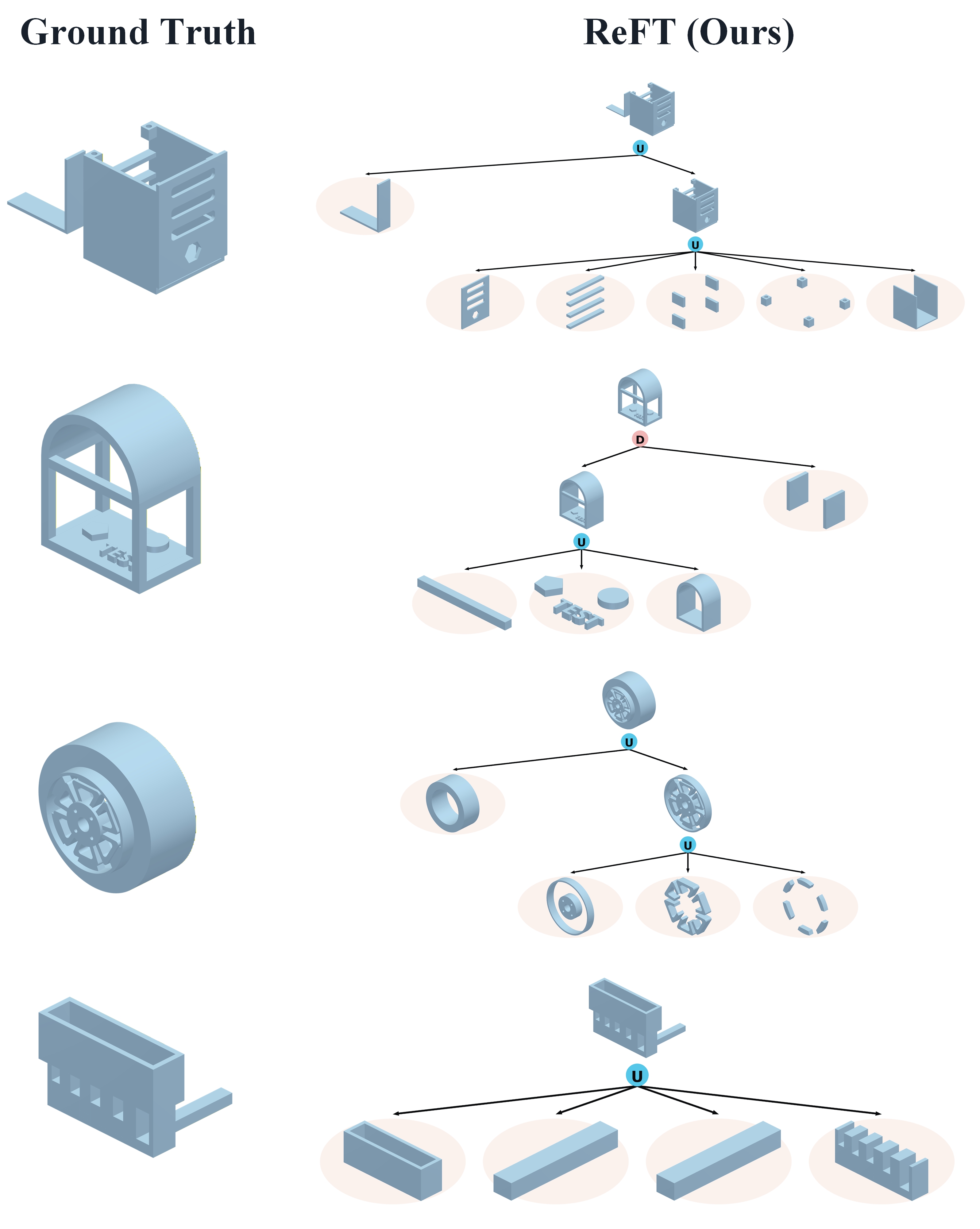}
\caption{Additional qualitative results of ReFT on B-Rep models.
The visualized feature trees demonstrate that ReFT recovers
structured parametric operations with coherent additive and
subtractive feature relationships.}
\label{fig:supp3}
\end{figure*}

%% file: Appendix/Figures/FigA4.tex
\begin{figure*}
\centering
\includegraphics[width=.98\textwidth,height=.94\textheight,keepaspectratio]{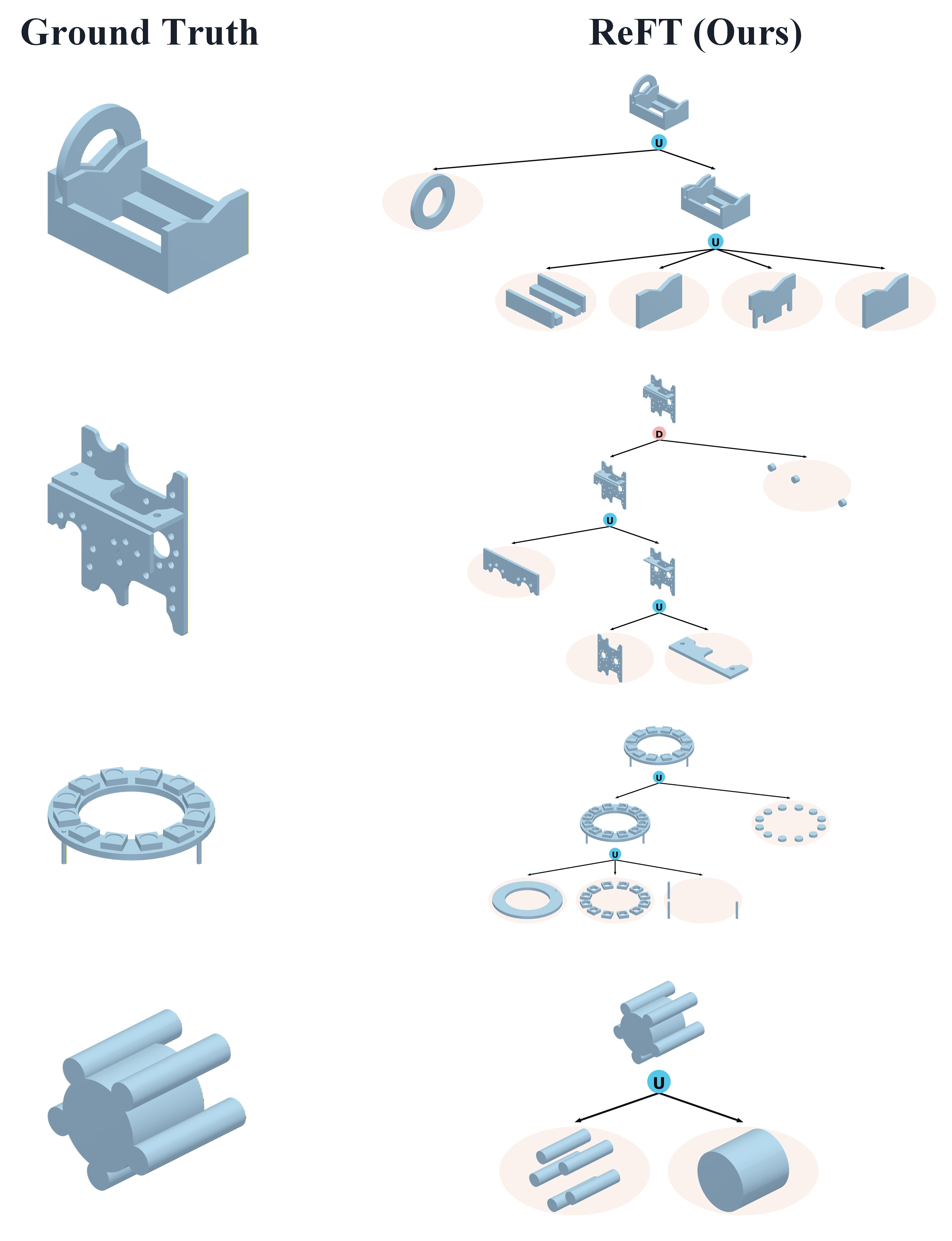}
\caption{Additional qualitative results of ReFT on B-Rep models.
The visualized feature trees demonstrate that ReFT recovers
structured parametric operations with coherent additive and
subtractive feature relationships.}
\label{fig:supp4}
\end{figure*}

%% file: Appendix/Figures/FigA5.tex
\begin{figure*}
\centering
\includegraphics[width=.98\textwidth,height=.94\textheight,keepaspectratio]{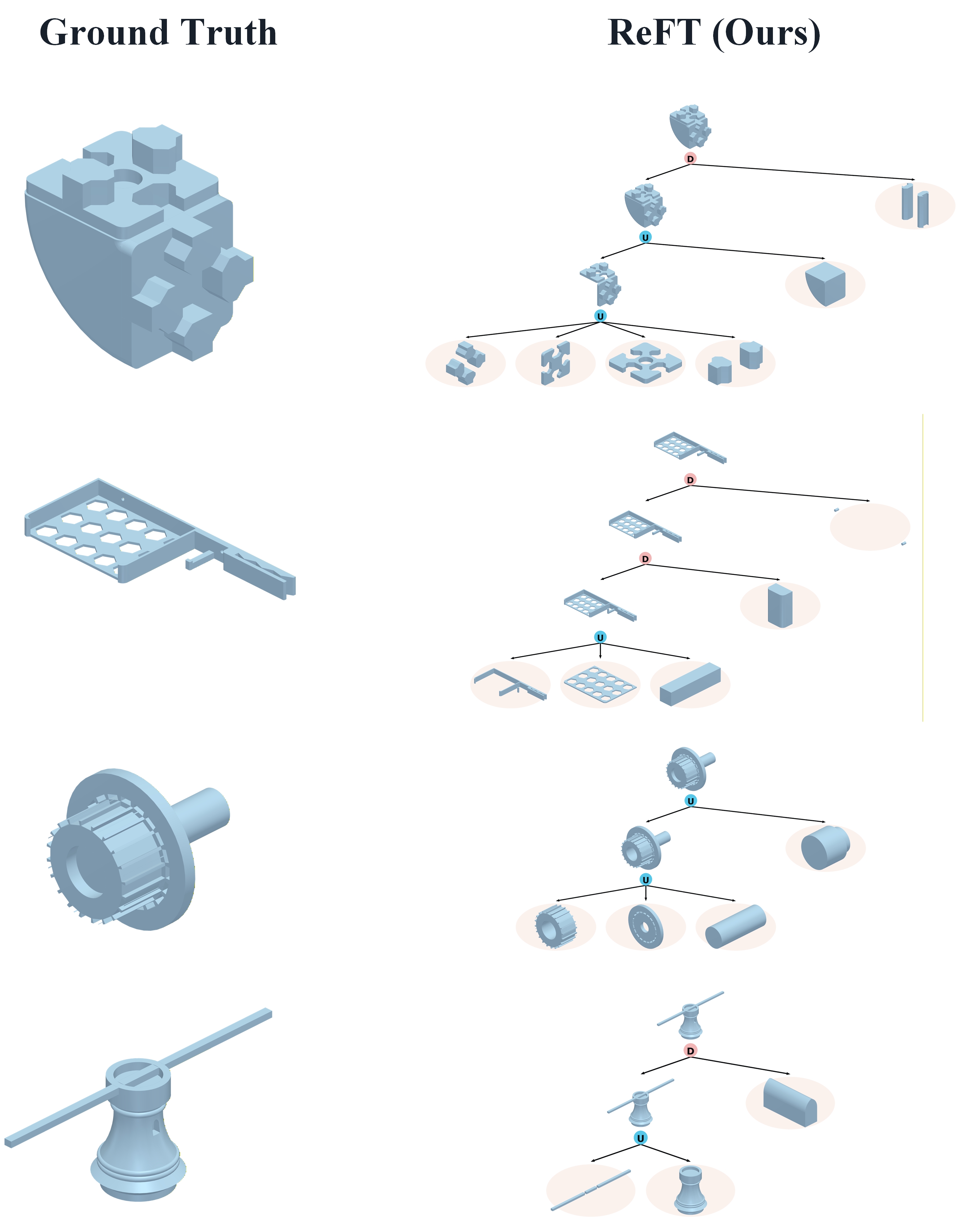}
\caption{Additional qualitative results of ReFT on B-Rep models.
The visualized feature trees demonstrate that ReFT recovers
structured parametric operations with coherent additive and
subtractive feature relationships.}
\label{fig:supp5}
\end{figure*}

%% file: Appendix/Figures/FigA6.tex
\begin{figure*}
\centering
\includegraphics[width=.98\textwidth,height=.94\textheight,keepaspectratio]{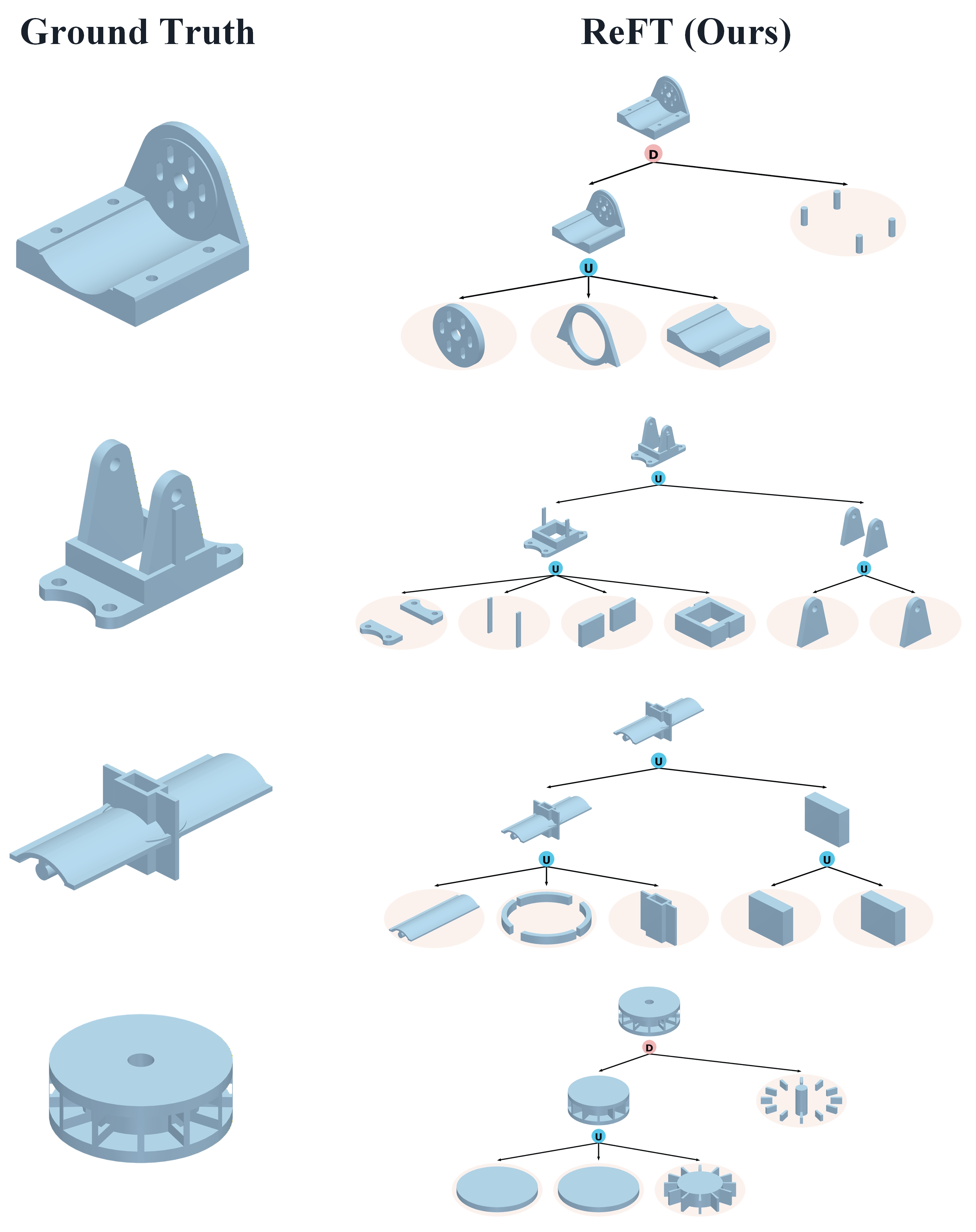}
\caption{Additional qualitative results of ReFT on B-Rep models.
The visualized feature trees demonstrate that ReFT recovers
structured parametric operations with coherent additive and
subtractive feature relationships.}
\label{fig:supp6}
\end{figure*}